\documentclass{article}
\usepackage[dblblindworkshop, final]{neurips_2026}
\workshoptitle{Transitioning from Pre-Training to Post-Training}

\usepackage[utf8]{inputenc} 
\usepackage[T1]{fontenc}    
\usepackage{hyperref}       
\usepackage{url}            
\usepackage{booktabs}       
\usepackage{amsfonts}       
\usepackage{nicefrac}       
\usepackage{microtype}      
\usepackage{xcolor}         
\usepackage{graphicx}
\usepackage{amsmath,amssymb,booktabs,graphicx,url}
\hypersetup{hidelinks}
\graphicspath{{figures/}}
\setcitestyle{authoryear,square}

\usepackage[normalem]{ulem}

\title{Enhancing Reasoning Reliability in LLMs with Tandem Training: Chess as a Model System}

\author{%
  Zhixiao Fu \\
  University of Toronto\\
  \texttt{zx.fu@mail.utoronto.ca} \\
  \And
  Difan Jiao \\
  University of Toronto\\
  \texttt{difanjiao@cs.toronto.edu} \\
  \And
  Ashton Anderson \\
  University of Toronto\\
  \texttt{ashton@cs.toronto.edu} \\
}

\begin{document}
\maketitle

\begin{abstract}
Reinforcement learning with verifiable rewards (RLVR) can improve downstream performance, yet prior work has reported inconsistencies between models’ reasoning and their final answers. Such inconsistencies can mislead humans or weaker models that rely on explanations to learn from or verify a model’s conclusions. 
We investigate whether post-training can improve reasoning reliability in chess while preserving task accuracy.
We extend standard RLVR with tandem training, a recent post-training method in which the model co-generates rollouts with a weaker partner: a frozen copy of its checkpoint before reinforcement learning.
We compare the resulting model with a standard RLVR baseline across reasoning factuality, confidence and compatibility with this partner. Our model improves reasoning claim factuality by 7.25 percentage points and reduces the negative log-likelihood of correct move notation by 40.8\%, while preserving chess move accuracy. When paired with the same weaker partner, the tandem-trained model achieves accuracy 2.72 percentage points higher than the standard RLVR baseline.

\end{abstract}

\section{Introduction}
\label{sec:introduction}
Reinforcement learning with verifiable rewards (RLVR) can improve downstream task performance, but rewards based solely on final answer correctness do not directly ensure the validity of intermediate reasoning. In mathematical reasoning, standard RLVR training can attain strong performance while retaining errors in otherwise successful traces \citep{uesato2022solving,lightman2024lets,guo2025right}. In planning, improvements in solution accuracy under RL need not coincide with improvements in trace validity \citep{valmeekam2026beyond}. Chess studies likewise find that stronger move selection can coexist with explanations inconsistent with the selected move \citep{dionisopoulos2026reasoning}. These findings motivate a question that answer accuracy alone 
cannot resolve: \emph{can post-training with outcome-only rewards make reasoning traces more reliable, without explicit process supervision?} 

This question matters when humans or weaker models rely on reasoning traces to learn from explanations or check their conclusions \citep{uesato2022solving,ho2023reasoning}: a correct final answer can still be accompanied by misleading intermediate claims. In free-form  textual reasoning,  
however, claims can be ambiguous and depend on implicit assumptions, making it difficult to establish ground truth for individual steps \citep{golovneva2023roscoe,lightman2024lets}. Studying trace reliability therefore calls for a task with explicit states and transition rules, against which intermediate claims can be checked independently.

Chess provides the explicit states and rules needed for this study. Claims about pieces, legal moves, and resulting positions can be checked independently, making it possible to assess reasoning traces separately from final answers. Prior work has used chess to study state tracking \citep{toshniwal2022chess}, post-training \citep{dionisopoulos2026reasoning}, and explanation factuality \citep{hebbar2026hallucinations}. We use it to test whether outcome-only training improves the validity of reasoning traces alongside answer accuracy.

Using chess as our model system, we study tandem training, an RLVR procedure in which a trainable senior model and a frozen junior model jointly generate each response. The senior’s reward depends only on their final answer \citep{west2026tandem,jiao2026tandemrl}. We hypothesize that this setup encourages the senior to produce accurate reasoning that the junior can successfully continue, since misleading intermediate claims could derail the junior and lead to an incorrect final answer.  We investigate whether this collaborative pressure improves reasoning reliability without explicit process supervision.

In this work, we initialize the trainable models for standard RLVR and tandem RLVR from C1, \citep{tang2026grounded}, a chess language model supervised fine-tuned (SFT) on expert-distilled reasoning traces. Its existing chess ability provides a starting point for RLVR, allowing us to examine how further training affects reasoning reliability. Both methods reward final-move correctness. In tandem training, only tokens generated by the senior model contribute to policy updates, while the junior remains a frozen copy of the initial C1 model.

\begin{figure}[t]
\centering
\includegraphics[width=\linewidth]{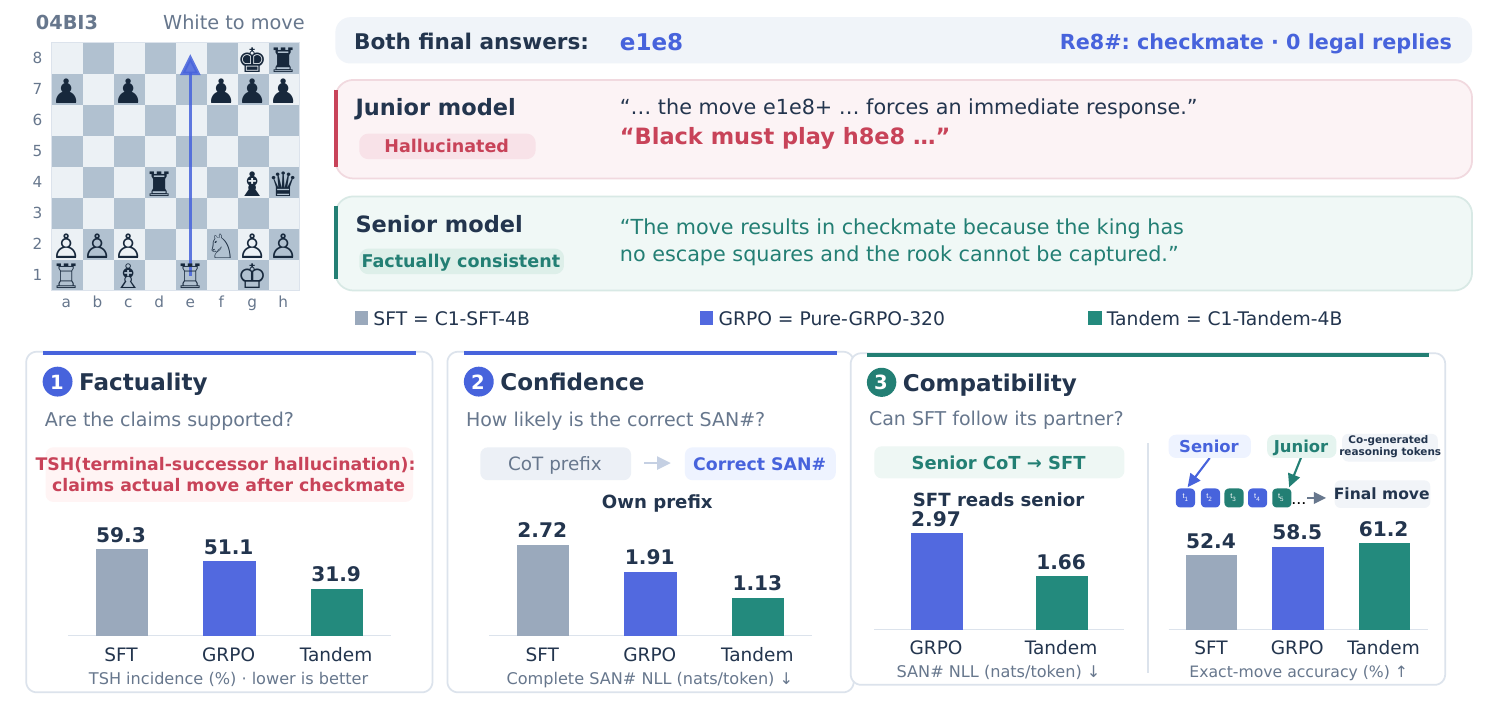}
\caption{Three lenses of reasoning reliability, illustrated by puzzle \texttt{04BI3}. Appendix~\ref{app:tsh-case} gives verification details.}
\label{fig:tsh-case}
\end{figure}

To assess how training affects reasoning reliability, we compare the tandem RLVR model with the initial C1 model and a standard RLVR baseline through three complementary lenses. We assess \emph{factuality} through terminal-successor hallucination (TSH), which occurs when a reasoning trace presents a continuation from an environment-verified terminal state as actual play. For example, the junior model in Figure~\ref{fig:tsh-case} claims that Black must play \texttt{h8e8} after \texttt{e1e8}, even though \texttt{e1e8} delivers checkmate and leaves Black with no legal reply. We measure \emph{confidence} through the negative log-likelihood (NLL) of answer-move tokens within the model's reasoning. For \emph{compatibility}, we measure the frozen junior, C1’s teacher-forced NLL for answer moves in senior-generated traces and the pair's collaborative puzzle-solving accuracy.
Across these three lenses, tandem RLVR improves on standard RLVR, reducing TSH incidence among correct solutions by 37.6\% and answer-move NLL within reasoning traces by 40.8\%. It also lowers the frozen junior partner’s NLL for senior-generated answer moves by 44.1\% and increases joint puzzle-solving accuracy by 2.72 percentage points. These findings suggest that tandem RLVR can improve reasoning reliability under outcome-only rewards without explicit process supervision.

We contribute a chess-based framework for evaluating reasoning reliability through externally verifiable errors, answer-move confidence, and compatibility with weaker agents. We also extend standard RLVR with tandem training and compare the resulting model with the initial C1 model and a standard RLVR baseline, testing whether collaborative rollout generation improves reasoning reliability within the same optimization family.

\section{Methodology}
\label{sec:method}
\subsection{Models, task, and evaluation}
We compare standard RLVR and tandem RLVR with their shared initialization, C1-SFT-4B \citep{tang2026grounded}, a chess language model trained on expert-distilled reasoning traces through supervised fine-tuning. Both RLVR variants use Group Relative Policy Optimization (GRPO) \citep{shao2024deepseekmath} and the same reward based on chess puzzle final move correctness. We refer to these variants as standard GRPO and tandem GRPO, respectively.

Our evaluation uses Lichess OneMove puzzles, excluding puzzle IDs present in the RL training data. 
We construct the solver’s position by applying the opponent’s setup move, then verify that the reference move is legal and produces checkmate with no legal replies. All models receive the same official C1 prompt, containing the FEN, piece locations, and legal moves. The prompt requests stepwise reasoning followed by a final move without revealing the puzzle’s tactical theme. Standalone responses use greedy decoding, and final answers are scored by exact match to the reference move.

\subsection{Factuality and terminal-successor hallucination}

A model can find the correct mating move while making false claims about the position or the moves played. To study these hallucinations, we audit reasoning traces in two stages. DeepSeek-V4-Flash first extracts atomic claims grounded in quoted spans of the trace and proposes verification queries. A fixed python-chess layer executes these queries from the authoritative position. A second pass uses the resulting evidence to label each claim as supported, contradicted, or unverifiable. Per-trace factuality is the fraction of verifiable claims labeled supported. Appendix~\ref{app:tsh-case} provides a concrete example of claim extraction, verification against the board state, and the contribution of claim labels to the trace-level factuality score.

We separately track terminal-successor hallucination (TSH), a recurring hallucination in our chess setting in which a trace presents a continuation from an environment-verified terminal state as actual play. Checkmate gives the verifier a clear stopping point against which to check such claims. We flag contradicted claims whose verifier evidence attempts or depends on a transition after a terminal state. Because this rule can also flag hypothetical continuations, we report the incidence of flagged traces as a proxy for TSH. Factuality comparisons use the same puzzles correctly solved by all models, holding puzzle identity and answer correctness fixed.

\subsection{Confidence in correct move notation}
We measure confidence through the conditional likelihood of correct move notation within the reasoning trace, before the final-answer line. We identify the first correct move mention and retain shared-correct puzzles where that mention uses Standard Algebraic Notation (SAN) in every compared model. The target is the complete canonical SAN move, including the checkmate marker “$\#$.” We combine the negative log-likelihood (NLL) of the move core with the NLL of “$\#$” at its right boundary, normalize by the number of scored tokens, and average across puzzles. 
Each model conditions on its own generated prefix, so this probe measures local support for correct notation rather than calibrated correctness probability.

\subsection{Compatibility with a weaker partner}
We assess compatibility through a fixed-junior likelihood probe and joint puzzle-solving accuracy. For the likelihood probe, C1-SFT-4B scores the same correct canonical SAN move under reasoning prefixes generated by standard GRPO and tandem GRPO by using teacher-forcing. Holding the scorer fixed measures how each senior’s reasoning supports continuation by the junior. We use paired puzzles correctly solved by both seniors and score at each trace’s first correct SAN mention.

To evaluate joint performance, we generate responses by pairing SFT with each checkpoint, including SFT itself in the control condition. At every token position, either model is selected with equal probability to emit the next token into their shared context. Token generation is greedy, and joint accuracy uses the same exact-final-move criterion across conditions. 

\section{Experiments}
\label{sec:experiments}\label{sec:results}

\subsection{Experimental Setup}
\label{sec:setup}

We compare tandem GRPO with standard GRPO and their shared C1 model (SFT) initialization. Standard GRPO provides the primary comparison, while SFT shows performance before reinforcement learning. We evaluate held-out Lichess OneMove puzzles using the same C1 prompt template and decoding settings. Each prompt provides the board position, piece locations, and legal moves, and requests stepwise reasoning followed by a final move without revealing the puzzle’s tactical theme. Reasoning reliability is assessed through the three lenses defined in Method. 

\subsection{RQ1: Does tandem improve reasoning factuality when final answers are correct?}
\begin{figure}[h]
    \centering
    \includegraphics[width=1\linewidth]{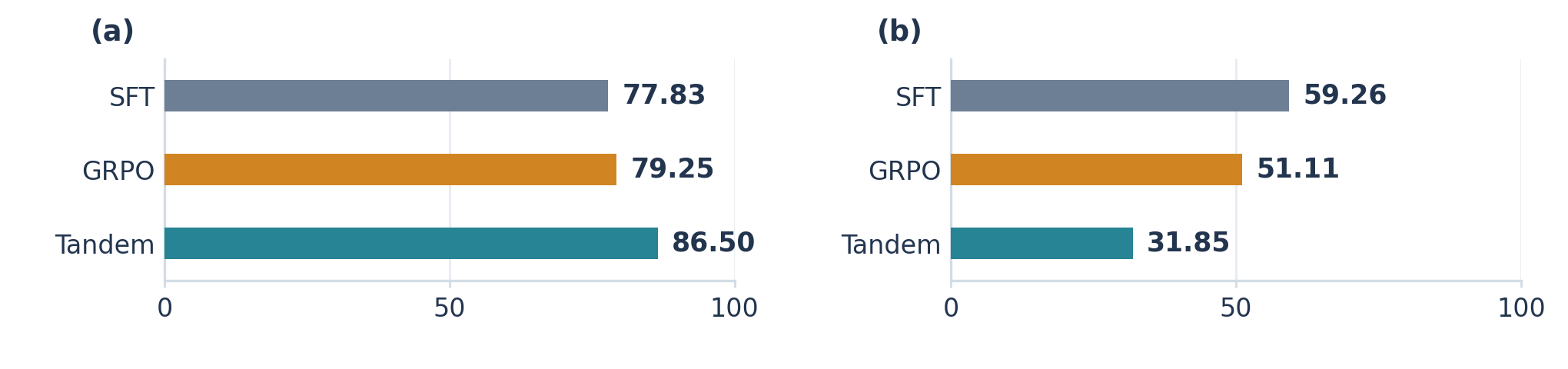}
    \caption{Factuality among jointly correct solutions. In both panels, the y-axis lists the models (SFT, GRPO, and Tandem). The x-axis shows (a) mean per-trace factuality (\%, higher is better) and (b) terminal-crossing incidence (TSH, \%, lower is better).}
    \label{fig:grpo_fact}
\end{figure}

A correct final answer can still be accompanied by false intermediate claims. We therefore audit reasoning traces on the shared subset of puzzles correctly solved by all three models, comparing mean claim factuality and terminal-successor hallucination (TSH). Relative to the initial C1 model, standard GRPO improves mean factuality by 1.42 percentage points, whereas tandem GRPO improves it by 8.67 percentage points. Tandem GRPO thus exceeds standard GRPO by 7.25 percentage points (Figure~\ref{fig:grpo_fact}a). Tandem GRPO also reduces TSH incidence by 19.3 percentage points relative to standard GRPO (Figure~\ref{fig:grpo_fact}b), indicating fewer traces that present illegal continuations after checkmate as actual play. We envision that this reduction may reflect greater sensitivity to terminal-state constraints, where fabricated continuations could mislead the junior and compromise the jointly generated answer, creating an incentive to avoid such claims. With final-answer correctness held fixed, these comparisons show that tandem’s benefits extend to the factual quality of the reasoning accompanying successful solutions.

\subsection{RQ2: Does tandem increase confidence in correct move notation?}
\begin{figure}[htbp]
\centering
\includegraphics[width=\linewidth]{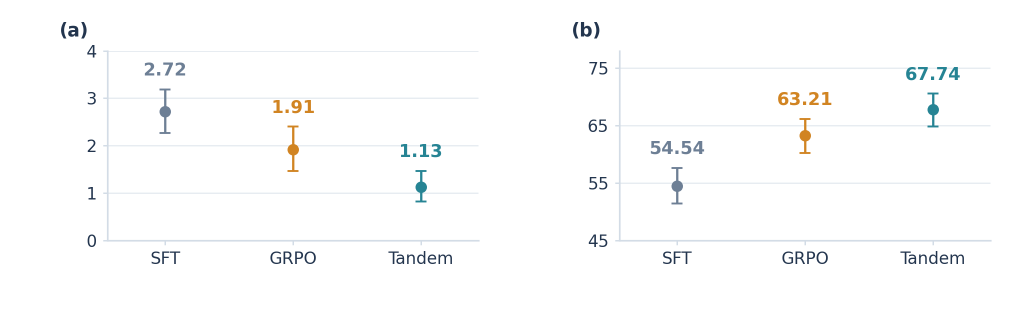}
\caption{Task performance and confidence in correct notation. In both panels, the x-axis lists the models (SFT, GRPO, and Tandem). The y-axis shows (a) mean token NLL of the complete SAN\# move under each model's own reasoning prefix and (b) standalone exact-move accuracy (\%).}
\label{fig:standaloneacc_confidence}
\end{figure}
Beyond factual correctness, we examine how confident models are in the correct move during their reasoning. We measure complete-SAN NLL under each model’s own reasoning prefix on shared eligible puzzles. Tandem lowers NLL by 0.78 nats per token relative to standard GRPO and 1.59 relative to SFT, reductions of approximately 41\% and 58\%, respectively (Figure~\ref{fig:standaloneacc_confidence}a). Because the target SAN includes the checkmate marker \texttt{\#}, this probe evaluates conditional confidence in the complete notation of the mating move. These reductions indicate greater local confidence in correct move notation within tandem-generated reasoning.

\subsection{RQ3: Does tandem improve compatibility with the weaker partner?}
\begin{figure}[h]
    \centering
    \includegraphics[width=1\linewidth]{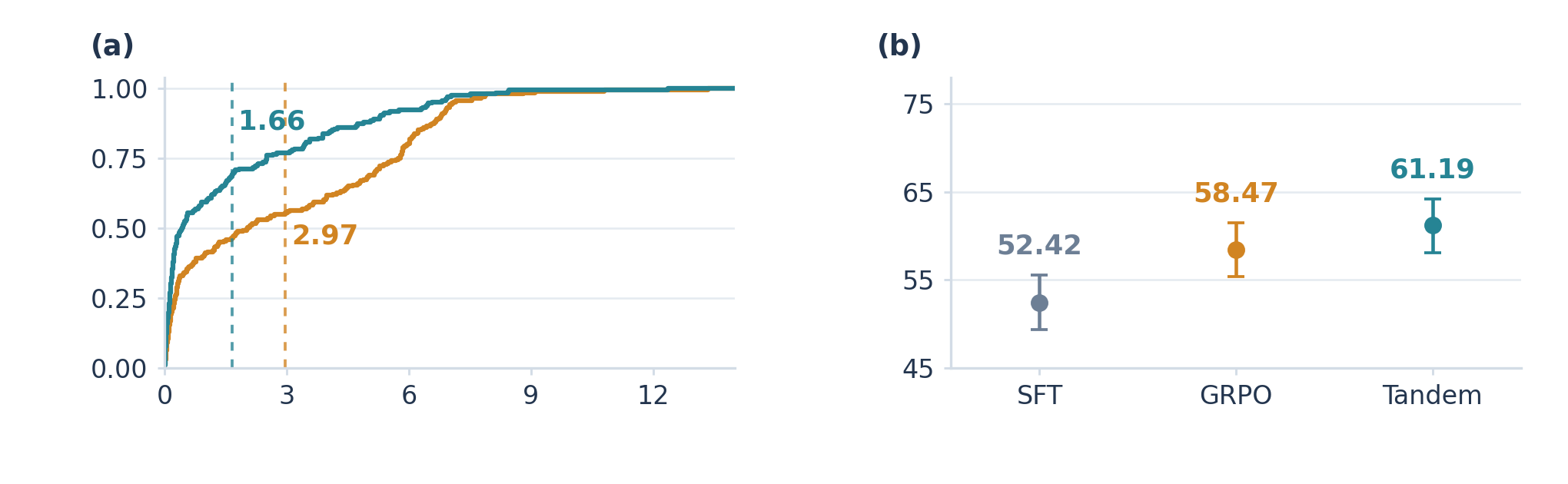}
    \caption{Compatibility with junior model, the frozen SFT. (a) Cumulative fraction of examples (y-axis) by junior NLL (x-axis) under GRPO (orange) and Tandem (teal) reasoning. Vertical dashed lines mark the mean. (b) Co-generation accuracy (\%, y-axis) for SFT, GRPO, and Tandem (x-axis).}
    \label{fig:grpo_compatibility}
\end{figure}

To assess whether tandem training encourages reasoning that the junior can successfully continue, we evaluate two complementary measures: the frozen SFT junior’s teacher-forced NLL for chess answer move tokens conditioned on each senior’s reasoning prefix, and the pair’s co-generation accuracy. Compared with standard GRPO, tandem GRPO lowers junior NLL by 1.31 nats per token, a reduction of approximately 44\% (Figure~\ref{fig:grpo_compatibility}a). This indicates that answer-move tokens in tandem-generated traces are more predictable to the frozen junior. When paired with the same frozen C1 junior, the tandem-trained senior also achieves co-generation accuracy 2.72 percentage points higher than the standard GRPO senior (Figure~\ref{fig:grpo_compatibility}b).
These results provide complementary evidence of greater compatibility with the evaluated junior. They also motivate a broader hypothesis: tandem training produces reasoning that is easier for weaker agents and human readers to follow. This interpretation remains to be tested with additional junior partners and direct human evaluation.

\subsection{Task performance}
Having observed gains in reasoning factuality, confidence in correct move notation, and compatibility with a weaker partner, we now ask whether these gains come at a cost to standalone puzzle-solving accuracy. On the same chess evaluation dataset, Tandem GRPO achieves 67.74\% exact-move accuracy, 4.53 percentage points above standard GRPO (63.21\%; Figure~\ref{fig:standaloneacc_confidence}(b)). Together with the findings on reasoning factuality, confidence in correct move notation, and compatibility with the frozen junior, this result indicates that tandem training improves the reliability of the senior's reasoning while preserving the senior's standalone task performance in this setting.

\section{Conclusion}
\label{sec:conclusion}
Using chess as a model system, we find that tandem training can improve reasoning reliability without explicit process supervision. Compared with standard RLVR, tandem RLVR in the same GRPO optimization family improves task accuracy and mean factuality, lowers the TSH incidence, and increases confidence in correct move notation during reasoning. Its reasoning also receives higher likelihood from the frozen SFT junior and supports higher observed co-generation accuracy. These findings suggest that rewarding jointly generated solutions can encourage reasoning that is both more factual and more compatible with a weaker partner. Future work should evaluate multi-move reasoning, unseen junior partners, and other verifiable domains.

\section*{Acknowledgments}
We thank Joseph Tang for his helpful feedback on this work. We used the C1 model introduced by Tang and colleagues in our experiments. Zhixiao Fu’s research was supported by a Department of Computer Science Award from the University of Toronto.

\clearpage
\bibliographystyle{plainnat}
\bibliography{references}

@misc{shao2024deepseekmath,
  title         = {{DeepSeekMath}: Pushing the Limits of Mathematical Reasoning in Open Language Models},
  author        = {Shao, Zhihong and Wang, Peiyi and Zhu, Qihao
                   and Xu, Runxin and Song, Junxiao and Bi, Xiao
                   and Zhang, Haowei and Zhang, Mingchuan
                   and Li, Y. K. and Wu, Y. and Guo, Daya},
  year          = {2024},
  eprint        = {2402.03300},
  archivePrefix = {arXiv},
  primaryClass  = {cs.CL},
  url           = {https://arxiv.org/abs/2402.03300}
}

@inproceedings{toshniwal2022chess,
  title     = {Chess as a Testbed for Language Model State Tracking},
  author    = {Toshniwal, Shubham and Wiseman, Sam and
               Livescu, Karen and Gimpel, Kevin},
  booktitle = {Proceedings of the AAAI Conference on Artificial Intelligence},
  volume    = {36},
  number    = {10},
  pages     = {11385--11393},
  year      = {2022},
  doi       = {10.1609/aaai.v36i10.21390},
  url       = {https://ojs.aaai.org/index.php/AAAI/article/view/21390}
}

@inproceedings{golovneva2023roscoe,
  title     = {{ROSCOE}: A Suite of Metrics for Scoring Step-by-Step Reasoning},
  author    = {Golovneva, Olga and Chen, Moya and Poff, Spencer
               and Corredor, Martin and Zettlemoyer, Luke
               and Fazel-Zarandi, Maryam and Celikyilmaz, Asli},
  booktitle = {International Conference on Learning Representations},
  year      = {2023},
  url       = {https://openreview.net/forum?id=xYlJRpzZtsY}
}

@inproceedings{ho2023reasoning,
  title     = {Large Language Models Are Reasoning Teachers},
  author    = {Ho, Namgyu and Schmid, Laura and Yun, Se-Young},
  booktitle = {Proceedings of the 61st Annual Meeting of the Association
               for Computational Linguistics (Volume 1: Long Papers)},
  pages     = {14852--14882},
  year      = {2023},
  month     = jul,
  address   = {Toronto, Canada},
  publisher = {Association for Computational Linguistics},
  doi       = {10.18653/v1/2023.acl-long.830},
  url       = {https://aclanthology.org/2023.acl-long.830/}
}

@inproceedings{lightman2024lets,
  title     = {Let's Verify Step by Step},
  author    = {Lightman, Hunter and Kosaraju, Vineet and Burda, Yuri
               and Edwards, Harrison and Baker, Bowen and Lee, Teddy
               and Leike, Jan and Schulman, John and Sutskever, Ilya
               and Cobbe, Karl},
  booktitle = {International Conference on Learning Representations},
  year      = {2024},
  url       = {https://openreview.net/forum?id=v8L0pN6EOi}
}

@misc{guo2025right,
  title         = {Right Is Not Enough: The Pitfalls of Outcome Supervision
                   in Training {LLMs} for Math Reasoning},
  author        = {Guo, Jiaxing and Yang, Wenjie and Zhang, Shengzhong
                   and Xu, Tongshan and Du, Lun and Zheng, Da
                   and Huang, Zengfeng},
  year          = {2025},
  eprint        = {2506.06877},
  archivePrefix = {arXiv},
  primaryClass  = {cs.CL},
  doi           = {10.48550/arXiv.2506.06877},
  url           = {https://arxiv.org/abs/2506.06877}
}

@inproceedings{hamade2024designing,
  title     = {Designing Skill-Compatible {AI}: Methodologies and Frameworks in Chess},
  author    = {Hamade, Karim and McIlroy-Young, Reid and Sen, Siddhartha
               and Kleinberg, Jon and Anderson, Ashton},
  booktitle = {International Conference on Learning Representations},
  year      = {2024},
  url       = {https://arxiv.org/abs/2405.05066v1}
}

@inproceedings{west2026tandem,
  title     = {Tandem Training for Language Models},
  author    = {West, Robert and Anderson, Ashton and Kamar, Ece and Horvitz, Eric},
  booktitle = {Proceedings of the 19th Conference of the European Chapter of the Association for Computational Linguistics (Volume 1: Long Papers)},
  pages     = {8265--8278},
  year      = {2026},
  month     = mar,
  address   = {Rabat, Morocco},
  publisher = {Association for Computational Linguistics},
  doi       = {10.18653/v1/2026.eacl-long.386},
  url       = {https://aclanthology.org/2026.eacl-long.386/}
}

@misc{jiao2026tandemrl,
  title         = {Tandem Reinforcement Learning with Verifiable Rewards},
  author        = {Jiao, Difan and Singhal, Raghav and West, Robert and Anderson, Ashton},
  year          = {2026},
  eprint        = {2606.28166},
  archivePrefix = {arXiv},
  primaryClass  = {cs.AI},
  doi           = {10.48550/arXiv.2606.28166},
  url           = {https://arxiv.org/abs/2606.28166}
}

@misc{dionisopoulos2026reasoning,
  title         = {How Reasoning Evolves from Post-Training Data: An Empirical Study Using Chess},
  author        = {Dionisopoulos, Lucas and Majamaki, Nicklas and Ammanabrolu, Prithviraj},
  year          = {2026},
  note          = {Accepted at ICML 2026},
  eprint        = {2604.05134},
  archivePrefix = {arXiv},
  primaryClass  = {cs.LG},
  doi           = {10.48550/arXiv.2604.05134},
  url           = {https://arxiv.org/abs/2604.05134}
}

@misc{tang2026grounded,
  title         = {Grounded Chess Reasoning in Language Models via Master Distillation},
  author        = {Tang, Zhenwei and Wen, Qianfeng and Grief-Albert, Seth and Elgabra, Yahya and Yang, Blair and Dong, Honghua and Anderson, Ashton},
  year          = {2026},
  eprint        = {2603.20510},
  archivePrefix = {arXiv},
  primaryClass  = {cs.AI},
  doi           = {10.48550/arXiv.2603.20510},
  url           = {https://arxiv.org/abs/2603.20510}
}

@article{he2026harmful,
title   = {Diagnosing Harmful Continuation in Answer-Correct Long-CoT Training Traces},
author  = {He, Chen and Wu, Yuhao and Wang, Lei and Zhang, Wenxuan and Shen, Fumin},
journal = {arXiv preprint arXiv:2605.29288},
year    = {2026}
}

@article{hebbar2026hallucinations,
title   = {Hallucinations on the Board: Tool-Augmented Evaluation of LLM Chess Commentary},
author  = {Hebbar, S. Ashwin and Sheng, Peiyao and Oh, Sewoong and Viswanath, Pramod},
journal = {arXiv preprint arXiv:2608.04240},
year    = {2026}
}

@misc{uesato2022solving,
  title = {Solving Math Word Problems with Process- and Outcome-Based Feedback},
  author = {Uesato, Jonathan and Kushman, Nate and Kumar, Ramana and Song, Francis and Siegel, Noah and Wang, Lisa and Creswell, Antonia and Irving, Geoffrey and Higgins, Irina},
  year = {2022},
  eprint = {2211.14275},
  archivePrefix = {arXiv},
  primaryClass = {cs.LG},
  url = {https://arxiv.org/abs/2211.14275}
}

@article{valmeekam2026beyond,
  title = {Beyond Semantics: The Unreasonable Effectiveness of Reasonless Intermediate Tokens},
  author = {Valmeekam, Karthik and Palod, Vardhan and Stechly, Kaya and Gundawar, Atharva and Kambhampati, Subbarao},
  journal = {Transactions on Machine Learning Research},
  year = {2026},
  issn = {2835-8856},
  url = {https://openreview.net/forum?id=gDE7YcRC3F}
}
\clearpage

\appendix
\counterwithin{figure}{section}
\counterwithin{table}{section}
\counterwithin{equation}{section}
\section{Related Work}
\label{app:related-work}

\paragraph{Outcome correctness and reasoning quality.}
Outcome-based supervision evaluates a solution through its final answer, whereas process-based supervision evaluates intermediate reasoning. On GSM8K, similar final-answer error rates can accompany different rates of reasoning errors, motivating separate evaluation of successful traces \citep{uesato2022solving}. In a formal planning setting, models can reach correct solutions through invalid intermediate traces, even after training on valid traces \citep{valmeekam2026beyond}. These studies motivate our correctness-matched TSH audit: holding puzzle identity and final-answer correctness fixed exposes factual differences that an answer metric cannot reveal. Our factuality audit concerns observable claims against the board state; it does not establish that the text faithfully reports the model's internal computation.

\paragraph{Tandem training and handoff robustness.}
Tandem training co-generates responses with a frozen partner to encourage reasoning that a weaker model can continue, with an RLVR extension using GRPO \citep{west2026tandem,jiao2026tandemrl}. Related work on skill-compatible chess agents shows that compatibility with weaker partners is distinct from standalone playing strength \citep{hamade2024designing}. We adapt tandem training to chess reasoning in LLMs and evaluate its effects on factuality, confidence in correct move notation, and handoff robustness.

\paragraph{Chess post-training and tool-grounded auditing.}
Master Distillation uses Stockfish-informed explanations to prepare a language model for chess RLVR. The C1 pipeline combines supervised fine-tuning with DAPO-C1 and a binary final-move reward \citep{tang2026grounded}. Its released SFT checkpoint provides the initialization for our two post-training branches. Chess training data also shape subsequent reasoning: strong move selection can coexist with explanations inconsistent with the chosen move, while multi-move training trajectories can improve this consistency \citep{dionisopoulos2026reasoning}. For evaluation, ACT-Eval decomposes chess commentary into atomic claims and uses chess tools and expert references to assess factual correctness, conceptual coverage, and move quality \citep{hebbar2026hallucinations}. Our audit shares the principle of grounding claims in external chess evidence, but targets post-training differences and a specific terminal-state violation in correctly solved one-move puzzles. We use board-state checks for deterministic claims and retain an unverifiable category for claims those checks cannot resolve.

\paragraph{Continuation beyond a completed solution.}
Removing editor-identified post-conclusion suffixes from answer-correct mathematical training traces can improve subsequent SFT \citep{he2026harmful}. The boundary in this setting concerns when an answer is sufficiently supported and the consequences of retaining further text as supervision. TSH instead requires an externally verified terminal game state and an assertion of actual subsequent play. Additional explanation, restatement, or an explicitly hypothetical line is therefore insufficient for TSH. This distinction makes our target a factual contradiction of the environment's transition rules, rather than a criterion for stopping generation. The notation-likelihood probes probes complement that audit by measuring conditional likelihood in observed contexts, without serving as direct measures of global calibration or internal understanding.

\section{Evaluation Protocols and Metric Definitions}
\label{app:evaluation}
\subsection{Task and model comparison}
We evaluate C1-SFT-4B (SFT), standard GRPO, and tandem GRPO on held-out Lichess OneMove puzzles, excluding puzzle IDs used for RL training. Each puzzle provides the solver’s position after the opponent’s setup move. We verify that the reference move is legal and produces checkmate. The prompt supplies the board position and legal moves without identifying the puzzle’s tactical theme.

Task accuracy measures exact agreement between the parsed final move and the reference move. We use the last valid FINAL\_ANSWER entry; responses without a parseable final move are incorrect. Reasoning-trace evaluations exclude this final-answer entry. 

\subsection{Factuality}
We evaluate factuality on a fixed, matched subset answered correctly by all three models. The subset was initially selected from puzzles solved by SFT and tandem GRPO, then restricted to those also solved by standard GRPO. Selection uses puzzle metadata and final-answer correctness, not factuality judgments. This comparison therefore measures reasoning errors conditional on correct solutions, rather than their prevalence across all responses.

A two-stage auditing pipeline extracts atomic claims from each reasoning trace and labels them using deterministic chess evidence. Each extracted claim must include a supporting quotation from the trace. A Python chess verifier checks claims about board states, legal moves, and proposed continuations from the authoritative position. The judge then labels each claim as supported, contradicted, or unverifiable. Claims without sufficient task-grounded evidence remain unverifiable.

A trace’s factuality score is the number of supported claims divided by the number of supported plus contradicted claims. We report the mean of these per-trace scores, giving each puzzle equal weight rather than pooling claims across traces. Unverifiable claims do not enter the denominator. A trace is fully factual if it contains at least one supported claim and no contradicted claims. Traces without verifiable claims are excluded from the mean and are not counted as fully factual.

\subsection{Terminal-successor hallucination}
Terminal-successor hallucination (TSH) occurs when a trace presents a continuation from an environment-verified terminal state as actual play. It identifies a concrete reasoning error that can occur even when the final answer is correct.

Our automated indicator flags a trace when a contradicted claim contains verifier evidence marked no\_legal\_move\_after\_terminal or downstream\_from\_terminal\_error. TSH incidence is the proportion of traces with at least one such flag; multiple flagged claims within a trace count only once.

We use the same matched subset as the factuality evaluation. The reported indicator detects terminal-crossing errors in the audited continuations. It is not a separate semantic verification that every flagged continuation was asserted as actual play, since verifier flags can also arise in hypothetical variations.

\subsection{Confidence in the correct move}

We measure each model’s conditional confidence in the correct move where it first appears in the reasoning trace. For each model, we locate the chronologically first correct reference-move mention across UCI and SAN in the reasoning trace. We retain matched puzzles answered correctly by all three models where this first mention is SAN in every trace.

The main metric is complete-SAN negative log-likelihood (NLL), including the checkmate marker “\#”. An eligible mention must identify the correct move, but its original suffix may be “\#”, “+”, or absent. We combine the token NLL of the move core with the next-token NLL of the correct “\#” marker at the end of that core, then normalize by the number of scored tokens. Each model scores its own generated prefix, and we average the normalized scores equally across puzzles.

Scoring uses the saved text retokenized with the scoring model’s tokenizer. Target spans are aligned to complete tokens rather than character fragments. Lower NLL indicates greater conditional support for the correct move notation during reasoning.

\subsection{Compatibility with the frozen SFT partner}
We assess compatibility through fixed-junior likelihood scoring and joint puzzle solving.

For likelihood scoring, the frozen SFT model scores the correct complete-SAN target under prefixes generated by standard GRPO or tandem GRPO. We retain puzzles both seniors answer correctly and whose traces both contain a correct SAN move mention before the final-answer entry. We use the first correct SAN mention in each trace. 

The target construction and normalization follow Section B.4. Holding the junior’s weights and the correct target fixed isolates differences in its conditional likelihood under the two seniors’ reasoning contexts. Lower NLL therefore indicates greater predictive compatibility with the junior.

For joint puzzle solving, we pair the frozen SFT model with SFT, standard GRPO, or tandem GRPO on the full held-out task set. At each generated token, either partner is selected with equal probability to produce the next token greedily. Both models condition on the same shared prefix. Joint accuracy uses the same final-move exact-match criterion as standalone accuracy.

\section{Validation Accuracy During Training}
\label{app:validation}
\begin{figure}[h]
\centering
\includegraphics[width=0.7\linewidth]{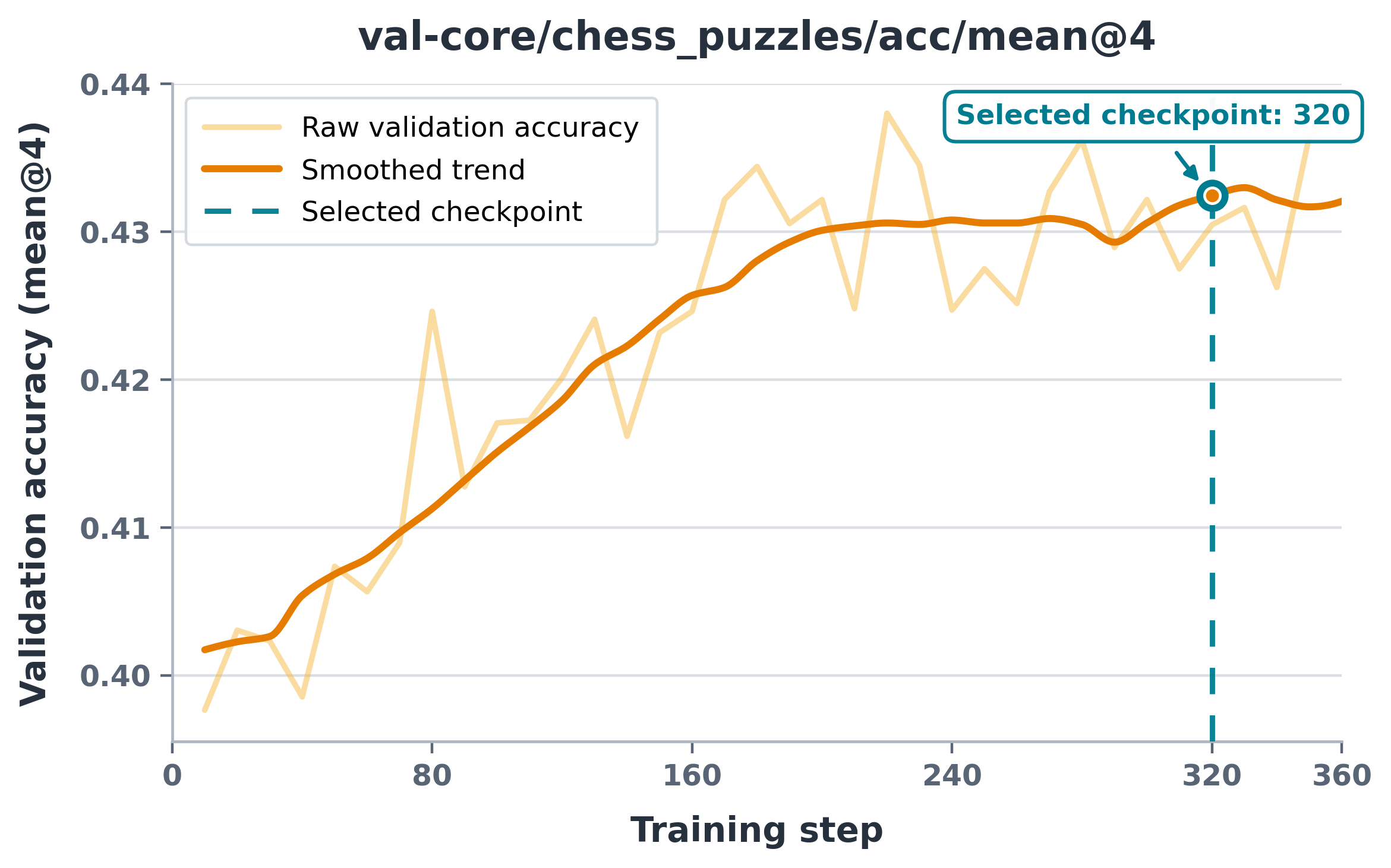}
\caption{Validation accuracy during Tandem training. The light curve shows raw values, the orange curve shows a smoothed trend, and the teal dashed line marks the selected checkpoint at step 320. The metric is reported as \texttt{mean@4}, following the training log.}
\label{fig:validation}
\end{figure}

Figure~\ref{fig:validation} shows validation accuracy (\texttt{mean@4}) during Tandem training. The smoothed trend increases early and then levels off, while individual evaluations fluctuate. mean@4 averages binary correctness over four generated responses per validation puzzle and then across puzzles. We select the tandem checkpoint at step 320 using monitored training and validation performance and evaluate standard GRPO at the same step to match the number of training updates.

\section{Model Training Details}
\label{app:training}

\paragraph{Initialization and baseline.}
C1-SFT-4B is the released checkpoint obtained by full-parameter fine-tuning of Qwen3-4B-Instruct-2507 on Stockfish-grounded reasoning traces \citep{tang2026grounded}. Standard GRPO and tandem GRPO initialize their trainable policy from this checkpoint. Tandem additionally uses a frozen partner initialized from the same SFT checkpoint. Both post-training branches use the same training data and GRPO hyperparameters, with a binary reward for exact agreement with the dataset-provided reference move.

\paragraph{Tandem optimization.}
An independent Bernoulli switch selects the token-generating policy at each position, with both policies conditioning on the same prompt and generated prefix. We optimize the trainable policy using GRPO. Let $a_t=1$ denote a token generated by the trainable policy. The loss mask is $m_t=\mathbf{1}[a_t=1]$: the policy loss is applied only where $m_t=1$. Partner-generated tokens affect subsequent context and the final reward but contribute no policy-loss terms. The partner remains frozen throughout training. Standard GRPO uses the same pipeline with trainable-policy selection probability set to 1, so all generated tokens contribute to the policy loss. Table~\ref{tab:training} lists the configuration used for tandem GRPO.

\begin{table}[h]
\caption{Training configurations for the main GRPO comparison.}
\label{tab:training}
\centering
\small
\begin{tabular}{lll}
\toprule
Setting & Standard GRPO & Tandem GRPO \\
\midrule
Policy initialization & C1-SFT-4B & C1-SFT-4B \\
Frozen co-generator & None & C1-SFT-4B \\
RL objective & GRPO & GRPO \\
Policy selection probability & $1.0$ & $0.5$ per token \\
Rollouts per prompt & 8 & 8 \\
Learning rate & $10^{-6}$ & $10^{-6}$ \\
Reward & Exact-match (0/1) & Exact-match (0/1) \\
Policy-loss positions & All generated tokens & Policy-authored tokens \\
Reported checkpoint & Step 320 & Step 320 \\
\bottomrule
\end{tabular}
\end{table}

\section{Input Position and Verification for the TSH Example}
\label{app:tsh-case}
Figure~\ref{fig:tsh-case} uses Lichess puzzle \texttt{04BI3}, with White to move from the following FEN:
\begin{quote}
\small\ttfamily
6kr/p1p2ppp/8/8/3r2bq/8/PPP2NPP/R1B1R1K1 w - - 0 19
\end{quote}
This example illustrates claim extraction and factuality evaluation using the SFT explanation in Figure~1. We consider two atomic claims grounded in quoted spans of the explanation. The notation \texttt{e1e8+} expresses the claim that \texttt{e1e8} gives check, while “Black must play \texttt{h8e8}” asserts that Black has a forced reply after this move.

We verify these claims by executing \texttt{e1e8} from the authoritative board position using \texttt{python-chess}. The move is legal, has SAN \texttt{Re8\#}, and produces checkmate with zero legal replies. The first claim is therefore supported: the move does give check. The second claim is contradicted because no reply is legal after checkmate. The proposed \texttt{h8e8} move is additionally blocked by Black's king on g8.

These illustrative claims contribute one supported claim and one contradicted claim to the factuality calculation. For the complete trace, we compute factuality as $(N\_{\mathrm{supported}}/(N\_{\mathrm{supported}}+N\_{\mathrm{contradicted}}))$, using all extracted verifiable claims. Unverifiable claims are excluded from the denominator.

\section{Numerical Results Behind the Figures}
\label{app:result-data}
Tables F.1–F.3 report the numerical results underlying Figures 2–4. Brackets indicate 95\% confidence intervals: Wilson intervals for binary rates and puzzle-bootstrap intervals for means. Table F.4 reports paired tandem-minus-standard-GRPO differences.

\begin{table}[htbp]
\centering
\small
\caption{Exact-match accuracy (\%) in Figures~2a and~4b, with
95\% Wilson intervals in brackets. Co-generation pairs frozen SFT
with the listed model; the SFT row is the SFT--SFT control.}
\label{tab:accuracy_numerical}
\begin{tabular}{lcc}
\toprule
Model & Standalone accuracy & Co-generation accuracy \\
\midrule
SFT
& 54.54 [51.43, 57.61]
& 52.42 [49.31, 55.51] \\
Standard GRPO
& 63.21 [60.16, 66.15]
& 58.47 [55.37, 61.50] \\
Tandem GRPO
& 67.74 [64.77, 70.58]
& 61.19 [58.12, 64.17] \\
\bottomrule
\end{tabular}
\end{table}

\begin{table}[htbp]
\centering
\small
\setlength{\tabcolsep}{4pt}
\caption{Factuality and terminal-crossing incidence (\%).
Brackets show 95\% puzzle-bootstrap intervals for mean factuality
and Wilson intervals for the TSH indicator.}
\label{tab:factuality_numerical}
\begin{tabular}{lccc}
\toprule
Model
& Mean factuality
& \shortstack{Fully factual\\traces}
& \shortstack{TSH indicator} \\
\midrule
SFT
& 77.83 [74.84, 80.79]
& 25.93
& 59.26 [50.83, 67.18] \\
Standard GRPO
& 79.25 [75.85, 82.57]
& 36.30
& 51.11 [42.77, 59.40] \\
Tandem GRPO
& 86.50 [83.64, 89.20]
& 45.19
& 31.85 [24.59, 40.12] \\
\bottomrule
\end{tabular}
\end{table}

\begin{table}[!htbp]
\centering
\small
\caption{Complete-SAN\# NLL (nats/token; lower is better) with 95\% bootstrap intervals. Columns report own-model and fixed-SFT scoring of each model's reasoning.}
\label{tab:nll_numerical}
\begin{tabular}{lcc}
\toprule
Model & Own-model NLL & Fixed-SFT-junior NLL \\
\midrule
SFT
& 2.7154 [2.2621, 3.1818]
& --- \\
Standard GRPO
& 1.9119 [1.4653, 2.3952]
& 2.9658 [2.5892, 3.3500] \\
Tandem GRPO
& 1.1286 [0.8273, 1.4651]
& 1.6595 [1.3613, 1.9765] \\
\bottomrule
\end{tabular}
\end{table}

\begin{table}[!htbp]
\centering
\small
\caption{Tandem-minus-GRPO differences with paired 95\% bootstrap intervals. Units: percentage points for rates, nats/token for NLL. Tests: exact McNemar for binary outcomes and sign-flip for NLL.}
\label{tab:paired_grpo_effects}
\begin{tabular}{lcc}
\toprule
Metric & Difference & Paired 95\% CI \\
\midrule
Standalone accuracy
& $+4.54$
& $[1.92, 7.26]$
 \\
Mean factuality
& $+7.24$
& $[3.90, 10.57]$
\\
TSH indicator
& $-19.26$
& $[-28.15, -10.37]$
\\
Own-model NLL
& $-0.7832$
& $[-1.1704, -0.4105]$
 \\
Fixed-junior NLL
& $-1.3064$
& $[-1.6788, -0.9415]$
\\
Co-generation accuracy
& $+2.72$
& $[-0.30, 5.75]$
\\
\bottomrule
\end{tabular}
\end{table}

\section{Reproducibility Details}
Accuracy uses 992 held-out OneMove puzzles after excluding RL-training overlaps. Factuality and TSH use 135 puzzles correctly solved by all three models, selected through metadata-stratified sampling of SFT–tandem successes followed by filtering for GRPO correctness. Own-model NLL uses 114 jointly correct puzzles whose first correct-move mention is SAN in all three traces. Fixed-junior NLL uses 209 puzzles correctly solved by both seniors and containing correct SAN mentions in both traces.

Generation uses greedy decoding, seed 0, and a 1,024-token limit; co-generation selects either author independently with probability 0.5 per token. Comparisons are paired by puzzle. Binary rates use 95\% Wilson intervals; paired differences use 20,000-resample bootstrap intervals. Binary comparisons use exact McNemar tests, and NLL comparisons use 100,000-draw sign-flip tests.






 




\end{document}